\documentclass[10pt,twocolumn,letterpaper]{article}
\usepackage[pagenumbers]{cvpr}
\usepackage[T1]{fontenc}
\usepackage{microtype}
\usepackage{mathtools}
\usepackage{siunitx}
\usepackage{array}
\usepackage{multirow}
\usepackage{tabularx}
\usepackage{balance}
\definecolor{cvprblue}{rgb}{0.21,0.49,0.74}
\usepackage[pagebackref,breaklinks,colorlinks,allcolors=cvprblue]{hyperref}
\newcommand{\R}{\mathbb{R}}
\newcommand{\ind}{\mathbb{1}}
\newcommand{\NA}{\multicolumn{1}{c}{\textemdash}}
\newcommand{\bce}{\operatorname{BCE}}

\graphicspath{{figures/}}

\title{Visara: Lesion-Aware Ordinal Learning for Diabetic Retinopathy\\under Heterogeneous Supervision}
\author{Shubham Mishra\quad Saumya Agarwal\quad Pabitra Biswas\quad Raj Kumar Gupta\\Birla Institute of Technology and Science, Pilani}
\hypersetup{pdftitle={Visara: Lesion-Aware Ordinal Learning for Diabetic Retinopathy under Heterogeneous Supervision},pdfauthor={Shubham Mishra, Saumya Agarwal, Pabitra Biswas, Raj Kumar Gupta}}
\begin{document}
\maketitle
\begin{figure*}[t]
\centering
\includegraphics[width=\textwidth]{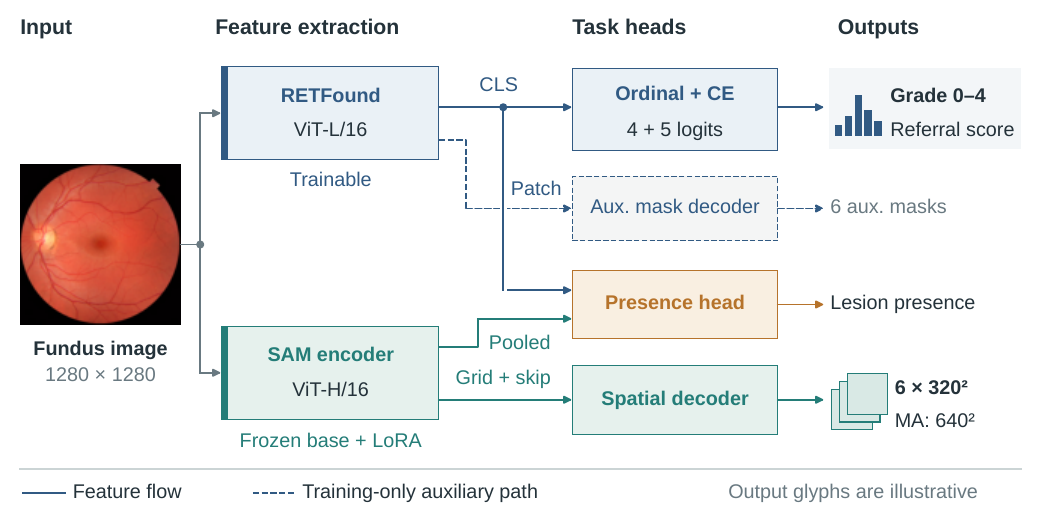}
\caption{Visara architecture. RETFound supplies a classification (CLS) token to the grading heads and patch tokens to an auxiliary mask decoder. The SAM image encoder supplies spatial and intermediate features to the primary lesion decoder. The presence head combines the RETFound CLS token with pooled SAM features. The dashed pathway is used for auxiliary supervision. The input is a reference fundus photograph by Mikael H\"aggstr\"om (CC0, \href{https://commons.wikimedia.org/wiki/File:Fundus_photograph_of_normal_left_eye.jpg}{Wikimedia Commons}). Output glyphs are illustrative.}\label{fig:architecture}
\end{figure*}
\begin{abstract}
Visara is a model for grading diabetic retinopathy and segmenting retinal lesions from color fundus photographs. Training these tasks jointly is difficult because pixel-level lesion annotations are scarce and disease grades are unevenly represented. We use a retinal foundation model for severity estimation and a second vision encoder for spatial features. The model learns from images with different annotation types through masked losses, auxiliary lesion supervision and an objective that penalizes errors around moderate disease. We train on FGADR and MMRDR and evaluate a fixed checkpoint across six datasets. The model reaches a quadratic weighted kappa of 0.853 on FGADR validation. On APTOS2019 and DDR, the area under the receiver operating characteristic curve for referral remains approximately 0.91, although agreement on the five severity grades declines. These results expose a difference between detecting referable disease and assigning its severity under dataset shift.
\end{abstract}

\section{Introduction}\label{sec:intro}
A fundus photograph can reveal both the severity of diabetic retinopathy (DR) and the retinal lesions associated with disease progression. The boundary between mild and moderate DR matters for screening because patients with moderate or more severe disease typically warrant specialist evaluation. Automated screening systems can discriminate referable DR in retrospective and prospective studies \cite{gulshan2016,ting2017,abramoff2018}. Assigning a severity grade also requires distinguishing adjacent stages, often from subtle differences in lesion type and distribution.

Two properties of retinal datasets complicate joint learning of severity and lesions. Pixel-level annotations require considerable manual effort, especially for small lesions. FGADR \cite{fgadr2021} provides dense annotations, whereas MMRDR \cite{mmrdr2026} supplies additional images with severity and lesion-presence labels. The two sources can support different parts of a common model if the training objective accounts for missing labels. The distribution of grades poses a second problem. In an ordered classification task, a model can achieve high agreement or referral discrimination while assigning few images to an intermediate grade. Errors across the moderate-DR boundary also affect referral decisions differently from errors between two referable grades.

A small cluster of microaneurysms may separate an early-stage image from a normal one, while later stages require evaluating lesion patterns across the retina. Localizing small lesions and combining evidence across distant retinal regions motivate retaining a high-resolution patch grid alongside a global representation.

We develop Visara to learn from these complementary annotations. A RETFound encoder \cite{retfound2023} estimates severity through ordinal and categorical heads. A Segment Anything (SAM) encoder \cite{sam2023} supplies spatial features to a lesion decoder, and an auxiliary decoder brings pixel-level supervision into the grading encoder. The model uses validity masks to restrict each task loss to available targets. We introduce a grade coverage penalty that discourages the disappearance of individual predicted grades, together with an asymmetric cost for undergrading and overgrading moderate DR.

We evaluate the model at three levels: referral discrimination, five-grade agreement and lesion localization. After selecting an exponential moving average (EMA) checkpoint on FGADR validation, we retain its weights across the held-out MMRDR split and the APTOS2019, DDR, BDRDR and TJDR collections. Referral AUROC is approximately 0.91 on APTOS2019 and DDR, despite weak recall of mild and moderate disease. The model reaches a quadratic weighted kappa (QWK) of 0.853 on FGADR validation.

Our contributions are:
\begin{itemize}
\item A dual-encoder model with annotation-aware training of severity, lesion presence and segmentation, including spatial supervision of the grading encoder.
\item Grade coverage and an asymmetric moderate-DR objective within cumulative severity estimation.
\item An evaluation across six datasets that characterizes the transfer of referral scores, individual severity grades and lesion masks using the same checkpoint.
\end{itemize}

\section{Related work}\label{sec:related}
\subsection{DR screening and generalization}
Automated DR screening has largely developed around image-level detection of referable disease. Gulshan et al. evaluated referral discrimination on two validation sets \cite{gulshan2016}. Ting et al. extended screening evaluation to multiethnic cohorts \cite{ting2017}. A subsequent prospective trial evaluated autonomous detection in primary care \cite{abramoff2018}. Sensitivity and specificity at a clinical operating point are central to these studies. The FGADR and DDR benchmarks extend the evaluation to disease grades and lesion masks \cite{fgadr2021,ddr2019}. Domain generalization methods address the differences between retinal imaging collections. Chokuwa and Khan proposed grade-conditioned fundus augmentation to increase source-domain diversity \cite{chokuwa2025}.

Our evaluation focuses on the behavior of severity estimates under dataset shift. We hold the model weights fixed and examine the separation of referable images from non-referable images alongside agreement on the five disease grades. The two measures capture different errors, particularly when a model preserves the ranking of referral scores but assigns intermediate grades poorly.

\subsection{Lesion-aware and heterogeneous learning}
Pixel annotations provide spatial targets for retinal abnormalities that image-level labels alone cannot specify. FGADR established a benchmark for segmentation, grading and transfer, including joint lesion and severity learning \cite{fgadr2021}. Lesion-Aware Transformers (LAT) used learned lesion filters for joint grade prediction and lesion discovery \cite{lat2021}.

LAT combines lesion-region activations derived from attention over encoded features. Visara predicts explicit masks for six predefined lesion categories, with direct supervision from pixel annotations. The FGADR benchmark includes a separate set of 1,000 graded images \cite{fgadr2021}; our development results use the 276-image validation partition of the densely annotated Seg-set.

A separate line of work addresses heterogeneous retinal inputs. DRAMA performed image quality assessment, lesion detection and DR grading across multiple fundus image types \cite{drama2025}. MMRDR provides multimodal retinal images and benchmarks foundation models for DR detection \cite{mmrdr2026}.

Visara addresses variation in supervision within color fundus photographs. It trains spatial decoders on available pixel masks and trains lesion presence and severity on a larger pool of images. The auxiliary decoder links lesion supervision to the retinal grading encoder, while a second encoder provides the principal segmentation features. 

\subsection{Foundation models and ordinal estimation}
Masked autoencoders learn visual representations by reconstructing missing image content \cite{mae2022}. SAM learns spatial representations for promptable segmentation \cite{sam2023}. Our adaptation of its encoder uses low-rank adapters \cite{lora2022}.

RETFound's pretraining proceeds from natural images to unlabeled retinal images, with separate models for color fundus photography and optical coherence tomography \cite{retfound2023}. Visara uses the color-fundus checkpoint. The original SAM model uses an image encoder, a prompt encoder and a mask decoder \cite{sam2023}. Our spatial branch uses image-encoder features before the SAM neck and a task-specific decoder, so the clinical lesion vocabulary comes from the supervised dataset labels. It does not require a point or box prompt at inference.

Ordinal regression represents ordered labels through decisions at successive class boundaries. Rank-consistent methods such as CORAL formalize this approach through cumulative binary targets \cite{coral2020}. Visara trains cumulative and categorical distributions jointly and adds penalties on underrepresented predicted grades and probability mass across the moderate-DR boundary. Temperature scaling \cite{guo2017} addresses probability calibration in the evaluation pipeline. We examine calibration separately from agreement on hard grades.

\section{Method}\label{sec:method}

\subsection{Problem formulation}
Let $x_i\in\R^{H\times W\times 3}$ be a color fundus image and $y_i\in\{0,1,2,3,4\}$ its DR grade. The five grades are no DR, mild nonproliferative DR (NPDR), moderate NPDR, severe NPDR and proliferative DR (PDR). We define a grade-based referral target $r_i=\ind[y_i\geq2]$. Appendix~\ref{supp:clinical} illustrates the clinical severity scale and lesion terminology. The task includes six lesion channels: microaneurysms (MA), hard exudates (HE), hemorrhages (HEM), soft exudates (SE), intraretinal microvascular abnormalities (IRMA), and neovascularization (NV).

Each training example contains a grade, a vector of available lesion-presence labels $a_i$, and a set of available lesion masks $m_i$. Let $u_{ic}$ denote whether a presence target for lesion $c$ is available, and $v_{ic}$ denote whether a mask target is available. The binary validity flags $u$ and $v$ distinguish annotated targets from missing annotations. A valid zero denotes a negative target. Missing targets contribute no loss. The model estimates severity and lesion attributes from a single image at inference.

\subsection{Dual-encoder architecture}
Figure~\ref{fig:architecture} shows the model. We resize the input to $1280\times1280$ pixels. RETFound ViT-L/16 yields a classification token $h_i\in\R^{1024}$ and $6400$ patch tokens $P_i\in\R^{6400\times1024}$. The SAM ViT-H image encoder yields spatial tokens with width 1280 and an intermediate feature map from block 16. Both token grids have spatial dimensions $80\times80$.

RETFound positional embeddings are interpolated from a $14\times14$ pretrained grid; SAM's absolute positional embeddings are interpolated from $64\times64$. At the common stride of 16 pixels, the decoder can operate on spatially aligned grids without having to reconcile different patch sizes. The $320\times320$ mask output corresponds to a four-pixel stride relative to the resized input, and the MA refinement head reduces that stride to two pixels.

\paragraph{Grading and lesion presence.} Two heads operate on the RETFound classification token. The first emits four cumulative logits $z_i\in\R^4$, and the second emits categorical logits $b_i\in\R^5$. The presence head concatenates $h_i$ with the projected global average of SAM spatial features. A binary classifier predicts the presence of each lesion from the joint representation.

\paragraph{Spatial decoding.} The main decoder reshapes SAM tokens into a grid and upsamples the features to $320\times320$. An intermediate SAM feature map supplies a skip connection. A refinement branch produces an additional $640\times640$ MA map. The RETFound patch tokens feed an auxiliary decoder with a $1\times1$ projection, two bilinear upsampling stages, and a six-channel output. The auxiliary objective supplies pixel-level gradients to the RETFound parameters shared with the grading heads. The SAM backbone weights remain frozen, with rank-8 adapters configured for the final four blocks. Appendix~\ref{supp:arch} describes the feature and adapter configurations, with detailed RETFound and SAM pathways in Figs.~\ref{fig:retfound_detail} and~\ref{fig:sam_detail}.

\subsection{Cumulative severity estimation}
For each threshold $k\in\{1,2,3,4\}$, define $t_{ik}=\ind[y_i\geq k]$. The ordinal head estimates $q_{ik}=\sigma(z_{ik})$. For an example with grade 2, the four targets are $(1,1,0,0)$. We train the head using weighted binary cross-entropy (BCE) with positive weights $w_k$. With label smoothing $\epsilon$, the smoothed target is
\begin{equation}
\tilde t_{ik}=(1-\epsilon)t_{ik}+\epsilon(1-t_{ik}).
\end{equation}
The ordinal loss averages the weighted binary losses across examples and thresholds:
\begin{equation}\label{eq:ord}
\mathcal L_{\mathrm{ord}}=\frac{1}{4B}\sum_{i=1}^B\sum_{k=1}^4\bce_{w_k}(z_{ik},\tilde t_{ik}).
\end{equation}
The categorical head predicts $p_i^{\mathrm{ce}}=\operatorname{softmax}(b_i)$ and is trained with class-balanced cross-entropy.

Cumulative probabilities must satisfy $q_{i1}\geq q_{i2}\geq q_{i3}\geq q_{i4}$. We enforce monotonicity by a reverse cumulative maximum, $\bar q_{ik}=\max_{j\geq k}q_{ij}$. With $\bar q_{i0}=1$ and $\bar q_{i5}=0$, the ordinal grade distribution is
\begin{equation}\label{eq:decode}
p_{ic}^{\mathrm{ord}}=\bar q_{ic}-\bar q_{i,c+1},\quad c=0,\dots,4.
\end{equation}
The ordinal referral probability is $\bar q_{i2}$. The categorical counterpart is $\sum_{c=2}^4 p_{ic}^{\mathrm{ce}}$. A consistency term aligns the cumulative probabilities induced by the categorical and ordinal heads. The consistency term uses Kullback--Leibler (KL) divergence.

For example, cumulative probabilities $(0.90,0.65,0.20,0.05)$ produce grade probabilities $(0.10,0.25,0.45,0.15,0.05)$, a hard prediction of grade 2 and a referral score of 0.65. The same referral score can occur with a different most probable grade: changing the last two cumulative values to $(0.60,0.05)$ moves probability mass from grade 2 to grade 3 while preserving $\bar q_{i2}$.

\subsection{Learning from heterogeneous annotations}
\begin{figure*}[t]
\centering
\includegraphics[width=\textwidth]{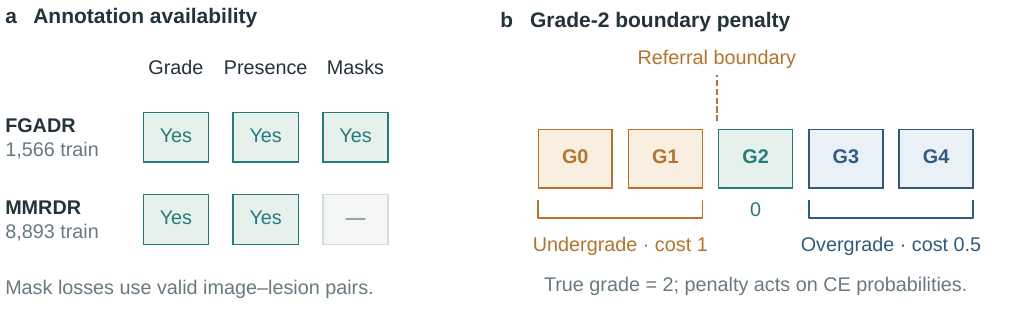}
\caption{Supervision and boundary-aware training. (a) Both training sources provide grades and some lesion-presence supervision, while only FGADR provides pixel annotations. Validity flags exclude unavailable labels and masks from their task losses. (b) For a grade-2 image, the categorical loss penalty assigns twice the cost to probability mass below the referral boundary as to mass above grade 2.}\label{fig:supervision}
\end{figure*}

FGADR contributes dense supervision and MMRDR contributes additional grading and presence supervision. Figure~\ref{fig:supervision}a illustrates the annotation pattern. The segmentation loss combines BCE and overlap penalties on valid image-lesion pairs. For a per-channel loss $\ell_{ic}^{\mathrm{seg}}$, the masked objective can be expressed as
\begin{equation}\label{eq:mask}
\mathcal L_{\mathrm{seg}}=\frac{\sum_{i,c}v_{ic}\ell_{ic}^{\mathrm{seg}}}{\max(1,\sum_{i,c}v_{ic})}.
\end{equation}
The auxiliary mask decoder uses the same validity flags $v$. The presence objective uses BCE and the flags $u$. For MMRDR images, $v_{ic}=0$ for every lesion. The five mapped presence targets remain supervised, with $u_{i3}=0$ for soft exudates (using zero-based lesion indices). Appendix~\ref{supp:data} specifies the full mapping.

Consider a batch containing a fully annotated FGADR image and an MMRDR image with a hemorrhage-presence label. Both images contribute to the ordinal and categorical objectives. The FGADR mask supervises hemorrhage pixels in the main and auxiliary decoders. The MMRDR label contributes to the presence objective without specifying where the hemorrhage occurs. In particular, using a zero-filled mask as a target for the latter image would teach the decoders that the hemorrhage is absent everywhere. The validity flags prevent this conflicting supervision.

The segmentation objective combines BCE and Dice terms. Recall-weighted Tversky terms increase the penalty for false-negative pixels in selected lesion channels. The MA refinement loss uses the available high-resolution MA masks. Appendix~\ref{supp:arch} gives the overlap-loss definitions.

\subsection{Grade coverage and boundary-aware losses}
\paragraph{Grade coverage.} Training with imbalanced severity labels can produce a model that assigns little probability to intermediate grades. We add a differentiable penalty on the mean predicted probability of each grade in a batch. For $h\in\{\mathrm{ce},\mathrm{ord}\}$, let $\mu_c^h=B^{-1}\sum_i p_{ic}^h$. The loss is
\begin{equation}\label{eq:gcl}
\mathcal L_{\mathrm{cov}}=\sum_{h}\sum_{c=0}^4\big[\max(0,\tau-\mu_c^h)\big]^2.
\end{equation}
The final training configuration uses $\tau=0.10$. The penalty is active only below the floor, leaving the distribution above it unconstrained. Because it operates on the batch mean, its effect depends on the sampler and batch size.

With five grades and $\tau=0.10$, at least half of the probability mass would be needed to satisfy all five floors simultaneously. The remaining mass can follow the observed batch composition. A floor also differs from weighting examples of a rare true grade: it can remain active even when that grade is absent from the current labels. Coverage alone cannot guarantee that the corresponding images are correctly classified.

\paragraph{Asymmetric grade-2 penalty.} Let $\mathcal I_2=\{i:y_i=2\}$. We penalize undergrading and overgrading of moderate DR using the categorical probabilities:
\begin{equation}\label{eq:boundary}
\begin{aligned}
\mathcal L_{\mathrm{bd}}=\frac{1}{|\mathcal I_2|}\sum_{i\in\mathcal I_2}\Big(&p_{i0}^{\mathrm{ce}}+p_{i1}^{\mathrm{ce}}\\
&+\alpha(p_{i3}^{\mathrm{ce}}+p_{i4}^{\mathrm{ce}})\Big).
\end{aligned}
\end{equation}
We set $\alpha=0.5$ and define the loss to be zero when $\mathcal I_2$ is empty. The two terms penalize undergrading and overgrading, respectively. For a grade-2 example, the penalty assigns twice the cost to probability below the referral boundary (Fig.~\ref{fig:supervision}b). The categorical head shares RETFound features with the ordinal head and participates in the consistency loss.

\subsection{Joint objective and sampling}
The full training objective sums the task and regularization losses:
\begin{equation}\label{eq:total}
\begin{aligned}
\mathcal L ={}&\lambda_o\mathcal L_{\mathrm{ord}}+\lambda_c\mathcal L_{\mathrm{ce}}
+\lambda_s\mathcal L_{\mathrm{seg}}\\
&+\lambda_m\mathcal L_{\mathrm{ma}}+\lambda_p\mathcal L_{\mathrm{pres}}
+\lambda_a\mathcal L_{\mathrm{aux}}\\
&+\lambda_k\mathcal L_{\mathrm{cons}}+\lambda_g\mathcal L_{\mathrm{cov}}
+\lambda_b\mathcal L_{\mathrm{bd}}.
\end{aligned}
\end{equation}
The loss coefficients vary by training phase. During joint fine-tuning, a threefold FGADR sampling multiplier maintains exposure to pixel annotations. Grade multipliers increase the frequency of grades 1, 3 and 4. Appendix~\ref{supp:training} describes initialization, the phase-specific objectives and checkpoint selection.

\section{Experimental setup}\label{sec:experiments}
\subsection{Datasets and evaluation protocol}
\begin{table*}[t]
\centering\small
\caption{Evaluation datasets and label availability. Counts refer to the local evaluation collections. FGADR validation is used for model selection; MMRDR test is held out from a training-source dataset. BDRDR includes augmented derivatives.}\label{tab:datasets}
\begin{tabularx}{\linewidth}{@{}llrl>{\raggedright\arraybackslash}X@{}}
\toprule
Dataset & Evaluation role & Images & Labels & Protocol \\
\midrule
FGADR \cite{fgadr2021} & Development & 276 & Grade, masks & Stratified 85/15 train/validation split \\
MMRDR \cite{mmrdr2026} & Held-out source & 2,225 & Grade, presence & Provided CFP test partition \\
APTOS2019 & External grading & 3,657 & Grade & Local labeled benchmark; five records skipped \\
DDR \cite{ddr2019} & External grading & 12,522 & Grade & All usable splits; ungradable class excluded \\
BDRDR & External stress test & 22,133 & Grade & Local collection including augmented images \\
TJDR \cite{tjdr2023} & External segmentation & 349 & Masks & Local paired train and test masks \\
DDR \cite{ddr2019} & External segmentation & 757 & Masks & Paired lesion annotations across local splits \\
\bottomrule
\end{tabularx}
\end{table*}
\begin{table*}[t]
\centering\small
\caption{Grading results for the fixed epoch-19 EMA model. Horizontal rules separate development, held-out source and external evaluation. A dash denotes an unavailable metric. QWK and referral AUROC quantify distinct prediction tasks.}\label{tab:grading}
\begin{tabular*}{\linewidth}{@{\extracolsep{\fill}}llr*{6}{S[table-format=1.4]}@{}}
\toprule
Dataset & Role & $N$ & {QWK} & {Bal. acc.} & {Accuracy} & {Macro F1} & {Ref. AUROC} & {Ref. AUPRC} \\
\midrule
FGADR val & Development & 276 & 0.8530 & 0.6744 & 0.7428 & 0.6749 & 0.9260 & 0.9844 \\
\midrule
MMRDR test & Held-out source & 2,225 & 0.7333 & 0.4830 & 0.6787 & 0.4303 & 0.9147 & 0.8305 \\
\midrule
APTOS2019 & External & 3,657 & 0.6555 & 0.4245 & \NA & 0.3646 & 0.9102 & 0.8704 \\
DDR & External & 12,522 & 0.6559 & 0.4548 & 0.6033 & 0.3586 & 0.9103 & 0.8960 \\
BDRDR & External & 22,133 & 0.4787 & 0.3596 & 0.3644 & 0.2819 & 0.7844 & 0.8107 \\
\bottomrule
\end{tabular*}
\end{table*}
\begin{table*}[t]
\centering\small
\caption{Score-based operating points selected from each dataset's reported ROC summary. Sensitivity targets are retrospective, dataset-specific operating points.}\label{tab:operating}
\begin{tabular*}{\linewidth}{@{\extracolsep{\fill}}lrrrr@{}}
\toprule
Dataset & Target sens. & Spec. & PPV & NPV \\
\midrule
FGADR val & .90 & .787 & .954 & .627 \\
 & .95 & .660 & .932 & .738 \\
APTOS2019 & .90 & .741 & .704 & .916 \\
 & .95 & .628 & .636 & .949 \\
\bottomrule
\end{tabular*}
\end{table*}
\begin{figure*}[t]
\centering\includegraphics[width=\textwidth]{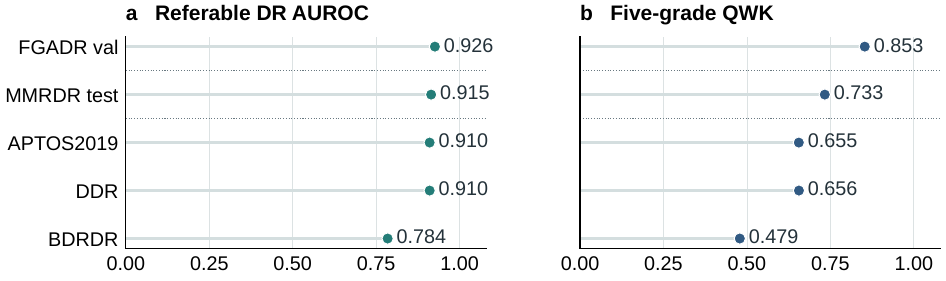}
\caption{Transfer of referral discrimination and five-grade agreement using the same EMA checkpoint. The horizontal dotted separators distinguish FGADR development, MMRDR held-out source evaluation and external collections. The two panels report different metrics on their respective scales.}\label{fig:transfer}
\end{figure*}
\begin{figure*}[t]
\centering\includegraphics[width=\textwidth]{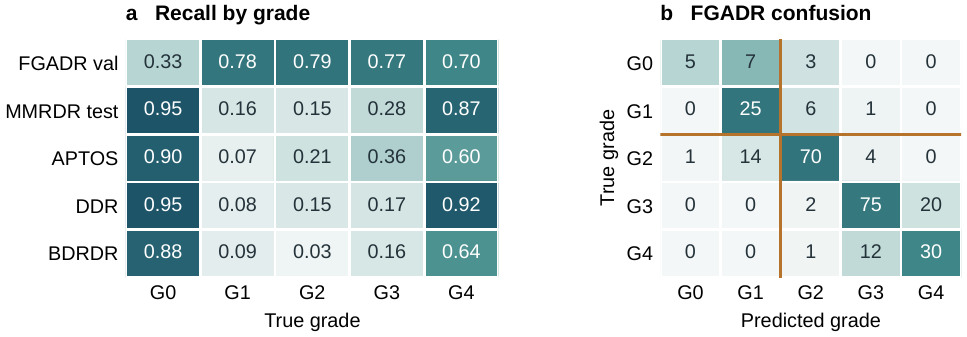}
\caption{Per-grade recall and FGADR validation confusion matrix. (a) Recall decreases for intermediate grades across the held-out and external datasets. (b) Counts are displayed in each cell, with color intensity normalized within true grade. The orange rules mark the grade-2 referral boundary. Cells below the horizontal rule and left of the vertical rule are hard-grade referral misses.}\label{fig:errors}
\end{figure*}
\begin{figure*}[t]
\centering\includegraphics[width=\textwidth]{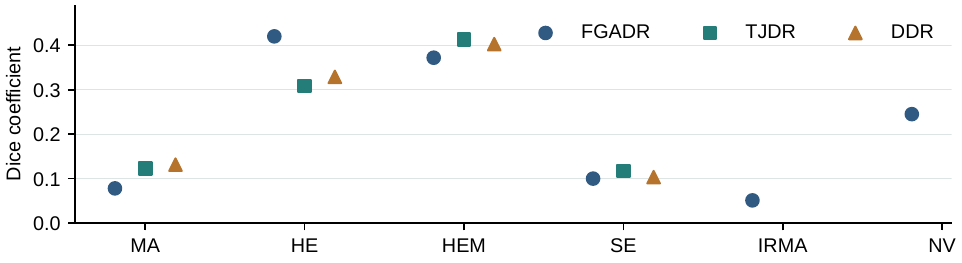}
\caption{Per-lesion Dice coefficients. FGADR includes six lesion types, while the external annotations cover four. Hemorrhages and hard exudates achieve higher overlap than microaneurysms and soft exudates in the reported external evaluations. Missing IRMA and NV markers indicate unavailable external annotations.}\label{fig:lesion}
\end{figure*}
We train on 1,566 FGADR images and 8,893 MMRDR color fundus photographs (CFP), yielding 10,459 training records before sampling. FGADR validation contains 276 images and is used for model selection and calibration. We hold the selected EMA checkpoint fixed for the subsequent benchmarks listed in Tab.~\ref{tab:datasets}. The MMRDR test split measures held-out source-domain performance. APTOS2019, DDR and BDRDR are external grading collections. TJDR and DDR provide external lesion masks. TJDR has no grade labels in our local collection. Appendix~\ref{supp:data} specifies the lesion mappings, including the different meanings of HE and EX in DDR.

The two training sources are imbalanced in different directions. Grade 0 accounts for 59.1\% of the MMRDR training set and 5.5\% of the FGADR training set. Grades 2 and 3 together account for 67.4\% of FGADR training images, compared with 23.1\% of MMRDR. Sampling thus affects both the relative frequency of severity labels and the number of images with pixel annotations. We retain the observed, unsampled evaluation distributions when reporting the benchmark results.

\subsection{Optimization and inference}
Training uses AdamW and bfloat16 mixed precision. The first joint-training phase adapts the FGADR-trained checkpoint to the two training sources. The second phase modifies the boundary-aware objective and uses EMA. We select epoch 19 of the revised second phase by FGADR validation QWK and retain its weights for all benchmarks. Appendix~\ref{supp:training} gives the training schedules, development experiments and checkpoint comparisons (Fig.~\ref{fig:recipe}). Appendix~\ref{supp:repro} describes the inference environment and implementation provenance.

\subsection{Metrics}
We report QWK, macro F1, balanced accuracy, accuracy and per-grade recall. QWK penalizes larger ordinal errors more heavily. We measure referral discrimination through the area under the receiver operating characteristic curve (AUROC) and the precision--recall curve (AUPRC), with grade 2 or higher as the positive class. Sensitivity and specificity are reported at the evaluated operating points. The ordinal hard-grade referral miss rate is computed separately from the confusion matrix. It is the fraction of referable images classified below grade 2. We report expected calibration error (ECE), Brier score and fitted temperature where available. For segmentation, we report Dice, intersection over union (IoU), pixel precision, recall and sampled pixel AUPRC. Missing annotations are excluded from applicable mask losses and metrics. Appendix~\ref{supp:metrics} gives the metric definitions and reporting conventions.

\subsection{Questions}
We examine how well the model distinguishes intermediate grades on the development set, how referral discrimination and five-grade agreement transfer, which grade transitions account for errors, and how well the model segments individual lesions.

\section{Results}\label{sec:results}
\subsection{RQ1: Learning intermediate severity grades}
On FGADR validation, the selected model correctly grades 25 of 32 mild-DR images and 70 of 89 moderate-DR images. Overall QWK reaches 0.8530 and balanced accuracy reaches 0.6744 (Tab.~\ref{tab:grading}). The corresponding mild- and moderate-DR recalls are 0.781 and 0.787. Appendix~\ref{supp:training} traces these grade boundaries through the development runs.

The initial second-phase run reached a grade-2 recall of 0.337, with 42 of 89 moderate images assigned grade 3 at epoch 15. In the selected checkpoint, only four moderate images are assigned grade 3. The recovery coincides with a reduction in the upper ordinal positive weights, a higher coverage floor and the introduction of the overgrading cost. The revised configuration also increases the weight for the highest ordinal threshold during training. These changes were evaluated jointly.

\subsection{RQ2: Transfer of referral scores and severity grades}

Referral discrimination transfers more consistently than five-grade agreement (Tab.~\ref{tab:grading}, Fig.~\ref{fig:transfer}). The referral AUROC is 0.9102 on APTOS2019, 0.9103 on DDR and 0.9147 on the held-out MMRDR split. QWK falls to approximately 0.656 on APTOS2019 and DDR. On BDRDR, both referral AUROC (0.7844) and QWK (0.4787) are lower.

AUROC measures the ranking of referral scores across thresholds. QWK depends on the assigned grades and their marginal distributions. The difference between the two metrics motivates examining errors at individual grade boundaries. Representation shift, annotation differences, prevalence and calibration are possible explanations for the transfer gap. BDRDR contains augmented images, so its reported sample count includes derivatives of source photographs.

\subsection{RQ3: Which grade boundaries fail?}
Intermediate-grade recall accounts for much of the visible transfer gap (Fig.~\ref{fig:errors}a). Mild-DR recall is 0.068 on APTOS2019 and 0.083 on DDR. Moderate-DR recall is 0.206 and 0.148, respectively. The endpoint grades, 0 and 4, have higher recall on both datasets. Even on the held-out MMRDR split, the model rarely assigns grades 1 and 2 correctly. This suggests that joint training alone leaves substantial differences in grade-level behavior across the two training sources.

The FGADR confusion matrix identifies where errors cross the referral boundary (Fig.~\ref{fig:errors}b). Of 89 moderate-DR images, 14 are assigned grade 1 and one is assigned grade 0. The grade-2 referral miss rate is therefore 16.85\%, of which 1.12 percentage points are grade-2-to-grade-0 errors. Across grades 2--4, the model misses 15 of 229 referable images. It correctly classifies 37 of 47 non-referable images, giving hard-grade referral sensitivity of 93.45\% and specificity of 78.72\%. Among the 15 normal images, seven are assigned grade 1 and three grade 2. Appendix~\ref{supp:metrics} gives the derived binary confusion matrix and the grade-level counts.

At a target referral sensitivity of 95\%, specificity is 0.660 on FGADR validation and 0.628 on APTOS2019 (Tab.~\ref{tab:operating}). The APTOS2019 specificity at a 90\% target is 0.741.

At the 95\% sensitivity target, the positive predictive value is 0.932 on FGADR and 0.636 on APTOS2019, whereas the negative predictive values are 0.738 and 0.949. FGADR validation contains 229 referable images among 276, a prevalence of 83.0\%. Predictive values depend on prevalence as well as sensitivity and specificity; a screening population with fewer referable cases can have a lower positive predictive value even at a similar operating point. FGADR achieves observed sensitivities of 0.904 and 0.952 at its two reported operating points. These score-based results characterize the sensitivity--specificity trade-off within each collection. They use thresholds selected from the evaluated ROC curves.

\subsection{RQ4: Lesion localization}
Hemorrhages and hard exudates have the highest overlap on the two external mask collections (Fig.~\ref{fig:lesion}). Hemorrhage Dice is 0.4130 on TJDR and 0.4024 on DDR, while hard-exudate Dice exceeds 0.30 on both. Microaneurysms and soft exudates have lower overlap. The six-channel mean Dice is 0.211 on FGADR validation. Across the four available channels, mean Dice is 0.2403 on TJDR and 0.2415 on DDR.

For a comparison restricted to the same lesion vocabulary, the arithmetic mean of the four corresponding FGADR channel values is 0.2425. The similar means conceal channel-level differences: external microaneurysm overlap is higher and hard-exudate overlap is lower. Differences in reference masks and metric aggregation preclude interpreting this comparison as evidence of equivalent segmentation performance.

High pixel recall often comes with low precision. For example, TJDR soft-exudate recall is 0.9468 and precision is 0.0622. DDR hard-exudate recall is 0.8443 with precision 0.2041. The decoder therefore assigns many positive pixels outside the reference masks. Lesion-size and object-level analyses could distinguish missed small lesions from overly broad mask predictions. Appendix~\ref{supp:bench} reports all external mask metrics.

\section{Discussion}\label{sec:discussion}
The central transfer result is the separation between referral discrimination and five-grade agreement. On APTOS2019 and DDR, the referral scores retain AUROC near 0.91, yet mild and moderate grades have low recall. This pattern makes intermediate grade boundaries a useful target for adaptation.

A comparison of source thresholds and four ordered thresholds fitted on a separate target calibration split would isolate the effect of the decision rule on QWK and per-grade recall. Both sets of thresholds should be assessed on the same untouched test split. Subsequent encoder fine-tuning could test the additional effect of representation adaptation.

The recorded calibration results offer one indication of threshold sensitivity. On APTOS2019, ECE decreases from 0.0763 to 0.0453 after applying the temperature fitted on FGADR validation ($T=0.686$). Under conventional logit scaling, this temperature sharpens the logits. The change in ECE concerns probability calibration; it does not establish a gain in five-grade recall. A joint assessment of reliability, grade agreement and fixed-threshold referral performance would be useful when selecting a target-domain calibration method.

Joint supervision also raises a question about the contribution of lesion learning to severity estimation. The auxiliary decoder gives RETFound a direct spatial training objective. The primary mask decoder produces a separate localization output. A controlled comparison with and without auxiliary supervision would measure its effect on grading, while lesion-region interventions would test whether the grading decision depends on the predicted abnormalities. The current mask results suggest that improving spatial precision is particularly important for small lesions and soft exudates.

\paragraph{Evaluation scope.} FGADR validation is the development set used for checkpoint selection and calibration. The external collections differ in acquisition, label policy and prevalence. BDRDR contains augmented derivatives, and five APTOS2019 records were excluded. Patient-level overlap and uncertainty require the original split manifests; repeated-seed estimates are unavailable. The study evaluates retrospective image-level predictions with a grade-based referral definition. Clinical referral also depends on factors such as diabetic macular edema and image quality. Prospective operating thresholds and clinical workflow outcomes remain to be evaluated.

\section{Conclusion}
Visara learns severity, lesion presence and lesion masks from complementary retinal annotations. The fixed-checkpoint evaluation shows that referral discrimination can transfer across datasets even when intermediate severity grades transfer poorly. Across the four common lesion categories, low microaneurysm and soft-exudate overlap identifies spatial precision as a priority. Evaluating grade boundaries separately from binary referral scores provides a clearer basis for selecting calibration procedures and subsequent improvements to the model.

\clearpage
\section*{LLM Usage Statement}
ChatGPT was used to assist manuscript restructuring, language editing, literature discovery, and the preparation of vector diagrams and plotting code. The underlying project journals document AI-assisted debugging and training discussions. The authors must review the manuscript, verify the results and citations, and confirm the complete list and extent of tools used before submission.
{\small
\bibliographystyle{ieeenat_fullname}
\bibliography{references}}
\clearpage
\onecolumn
\appendix
\section*{Appendix}
\noindent This appendix provides the architectural specification, data preparation, metric definitions, training procedure and model evolution, extended benchmark results, reproducibility details, and a clinical reference for the severity and lesion labels.
\section{Architecture and loss definitions}\label{supp:arch}
The specification in Tab.~\ref{tab:spec} expands the feature routing in Fig.~\ref{fig:architecture}. All spatial dimensions correspond to the final 1280-pixel input configuration. Appendix~\ref{supp:training} describes how this architecture evolved over three training iterations.
\subsection{Backbones and heads}
\begin{table}[htbp]\centering
\caption{Documented architectural specification. Parameter counts describe backbone sizes and are approximate; the complete model parameter count requires a checkpoint inspection.}\label{tab:spec}
\begin{tabularx}{\linewidth}{@{}p{1.7in}>{\raggedright\arraybackslash}X@{}}\toprule Component & Specification \\\midrule
RETFound & ViT-L/16, 24 blocks, 16 heads, width 1024, approximately 307M parameters \\
SAM & ViT-H/16, 32 blocks, 16 heads, width 1280, approximately 632M parameters; base weights frozen \\
SAM attention & 28 windowed-attention and four global-attention blocks, with intermediate features extracted at block 16 \\
Adapters & Rank 8; blocks 28, 29, 30, 31 (zero-based indexing, documented configuration) \\
Token grid & $80\times80$ spatial tokens for each encoder; RETFound includes a classification token \\
Grading & Four cumulative logits and five categorical logits from RETFound CLS \\
Presence & CLS concatenated with projected pooled SAM features; valid mapped lesion targets \\
Primary decoder & Spatial skip fusion; six $320\times320$ masks; $640\times640$ MA refinement \\
Auxiliary decoder & RETFound patch tokens, projection 1024 to 256, two $2\times$ upsampling blocks, six $320\times320$ outputs \\
\bottomrule\end{tabularx}
\end{table}
The SAM checkpoint is loaded from the ViT-H image encoder. The journals describe interpolation of the absolute positional embedding from $64\times64$ to $80\times80$, and interpolation of the global relative position biases from length 127 to 159. The SAM neck is bypassed to use transformer features directly. The base encoder is frozen, while the configured low-rank adapters operate on query, key and value projections. A checkpoint and source-code audit should establish exactly which adapter parameters are trainable in the selected run.

The auxiliary decoder applies mask supervision directly to RETFound patch features. A $1\times1$ convolution projects the 1024-dimensional features to 256 channels. Group normalization and GELU precede two bilinear upsampling stages. The subsequent convolution blocks reduce channel width to 128 and 64 before the six-channel projection. Its documented parameter count is approximately 468K. The auxiliary masks are used for training supervision; the principal mask outputs come from the SAM branch.
\begin{figure}[htbp]
\centering\includegraphics[width=\linewidth]{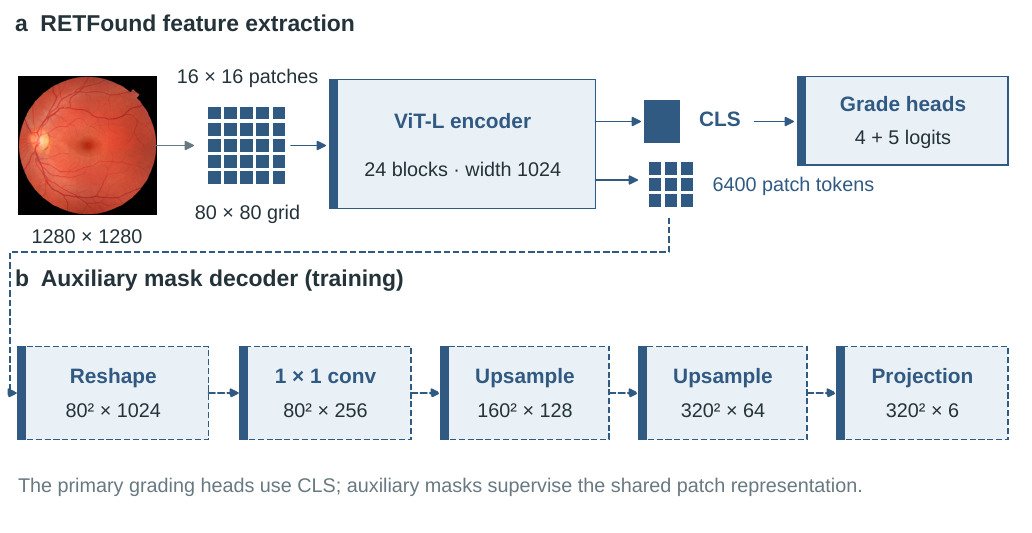}
\caption{RETFound feature routing in Visara. The retinal image is split into 16-pixel patches, and the 24-block encoder produces one classification token and 6,400 spatial tokens. The classification token feeds the two grading heads. The auxiliary decoder projects the patch grid and upsamples it twice for six-channel supervision. The encoder specification follows RETFound~\cite{retfound2023}; the task heads and auxiliary branch are Visara components. The photograph has the attribution in Fig.~\ref{fig:architecture}.}\label{fig:retfound_detail}
\end{figure}
\begin{figure}[htbp]
\centering\includegraphics[width=\linewidth]{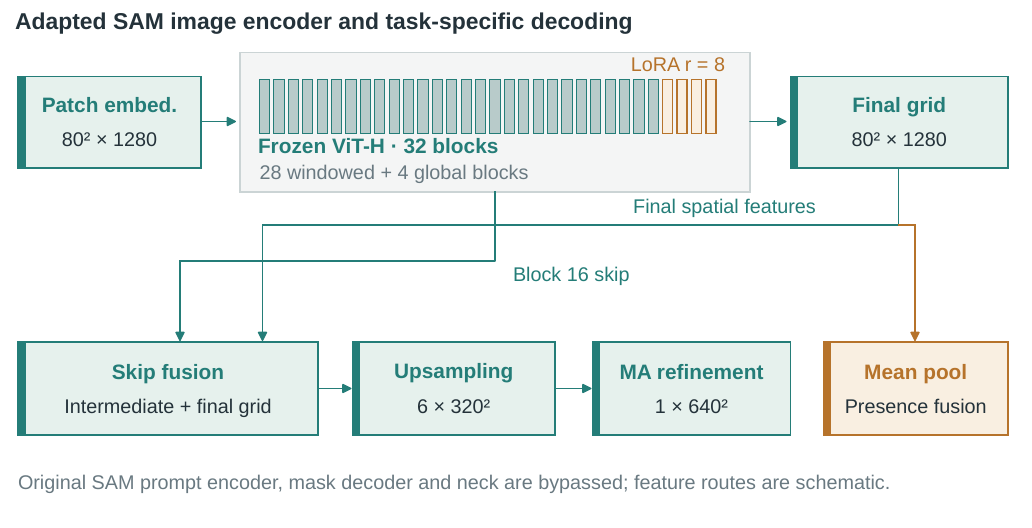}
\caption{SAM adaptation in Visara. The image encoder retains its ViT-H base~\cite{sam2023}, with positional interpolation for the 80-by-80 patch grid and low-rank adapters configured in its last four blocks. The final feature grid and the intermediate block-16 representation feed the task-specific decoder; pooled final features enter the lesion-presence head. The original SAM prompt encoder, neck and mask decoder are bypassed. Block glyphs indicate the adapter configuration, not the sequence of windowed and global attention.}\label{fig:sam_detail}
\end{figure}
Figures~\ref{fig:retfound_detail} and~\ref{fig:sam_detail} expand the two pathways in Fig.~\ref{fig:architecture}.
\subsection{Loss construction}
For an ordinal logit $z$ and target $t$, the weighted BCE term is
\begin{equation}
\ell_{w}(z,t)=-wt\log \sigma(z)-(1-t)\log(1-\sigma(z)).
\end{equation}
We use the documented smoothed binary target $\tilde t=(1-\epsilon)t+\epsilon(1-t)$ with $\epsilon=0.05$. With cumulative targets $t_{ik}=\ind[y_i\geq k]$, the ordinal head learns four correlated binary decisions. The categorical head learns a five-way class distribution. The categorical distribution induces cumulative probabilities $s_{ik}=\sum_{c=k}^4p^{\mathrm{ce}}_{ic}$. A consistency penalty aligns these cumulative quantities. The final loss module is needed to establish the KL direction, gradient handling and class-weight normalization.

For mask prediction, let $P$ be the vector of soft pixel predictions and $M$ the corresponding reference mask. Define $\mathrm{TP}=\sum_jP_jM_j$, $\mathrm{FP}=\sum_jP_j(1-M_j)$ and $\mathrm{FN}=\sum_j(1-P_j)M_j$. The general forms of the overlap losses are
\begin{align}
\mathcal L_{\rm Dice}&=1-\frac{2\mathrm{TP}+\delta}{2\mathrm{TP}+\mathrm{FP}+\mathrm{FN}+\delta},\\
\mathcal L_{\rm Tversky}&=1-\frac{\mathrm{TP}+\delta}{\mathrm{TP}+a\,\mathrm{FP}+b\,\mathrm{FN}+\delta}.
\end{align}
Here $\delta$ is a numerical stabilizer. With $b>a$, the Tversky term assigns greater weight to false negatives. The project records the use of recall-weighted overlap objectives for MA, IRMA and NV. Exact channel-specific coefficients and smoothing constants are not present in the final report.

For presence, the masked BCE objective has the form
\begin{equation}
\mathcal L_{\rm pres}=\frac{\sum_{i,c}u_{ic}\ell(z^{\rm pres}_{ic},a_{ic})}{\max(1,\sum_{i,c}u_{ic})}.
\end{equation}
The presence loss excludes missing image-level targets independently of the spatial mask loss. These equations describe the recorded objective; the final implementation is needed to confirm reduction and weighting.
\subsection{Coverage regularization and the asymmetric penalty}
Let $\mu_c=B^{-1}\sum_i p_{ic}$ denote the average predicted probability for grade $c$. The coverage penalty for a head is $\sum_c[\tau-\mu_c]_+^2$. Both grade distributions contribute. For a grade below the floor, the derivative with respect to $p_{ic}$ is $-2(\tau-\mu_c)/B$. Increasing the probability assigned to that grade reduces its penalty. At or above the floor the penalty and its derivative are zero. Because the softmax distribution is coupled across classes, the effect on logits also depends on the probabilities of the remaining classes.

The grade-2 penalty assigns cost 1 to predictions below grade 2, cost $\alpha=0.5$ to predictions above grade 2, and zero to grade 2. It is the expected cost under the categorical distribution for grade-2 images. A batch without grade-2 labels contributes zero. The ordinal loss still supervises all severity levels. Figure~\ref{fig:supervision} summarizes the data validity and the cost structure.

\section{Data preparation and label harmonization}\label{supp:data}
\subsection{Training sources and class distribution}
\begin{figure}[htbp]\centering\includegraphics[width=.96\linewidth]{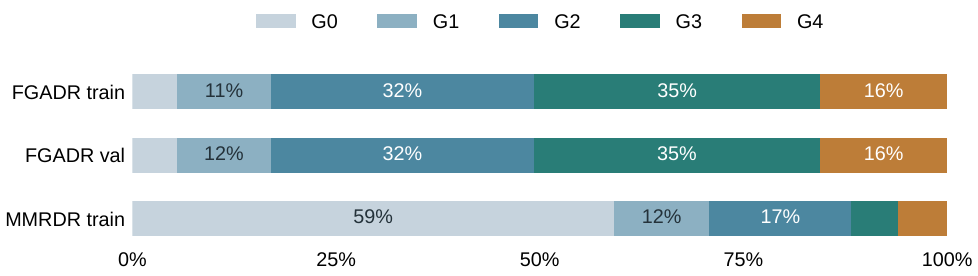}\caption{Distribution of grades in the training and validation sources. The shares are calculated from Tab.~\ref{tab:counts}.}\label{fig:composition}\end{figure}

FGADR Seg-set contains 1,842 images with five grade labels and lesion masks. The reported split is stratified by grade, with 1,566 training images and 276 validation images. MMRDR supplies 11,118 color fundus images in the local data collection, of which 8,893 belong to the training partition and 2,225 to the test partition. The OCT and ultra-widefield images in MMRDR were not used in these runs.
\begin{table}[htbp]\centering\caption{Severity distributions. The FGADR training counts are obtained by subtracting validation supports from the dataset totals. MMRDR counts are from the March 28 journal.}\label{tab:counts}
\begin{tabular*}{\linewidth}{@{\extracolsep{\fill}}lrrrrrr@{}}\toprule Split & G0 & G1 & G2 & G3 & G4 & Total\\\midrule
FGADR train & 86 & 180 & 506 & 550 & 244 & 1,566\\
FGADR validation & 15 & 32 & 89 & 97 & 43 & 276\\
MMRDR train & 5,256 & 1,043 & 1,550 & 503 & 541 & 8,893\\\midrule
Combined train & 5,342 & 1,223 & 2,056 & 1,053 & 785 & 10,459\\\bottomrule\end{tabular*}\end{table}
The datasets have complementary severity distributions (Fig.~\ref{fig:composition}). Grades 2 and 3 account for 1,056 of 1,566 FGADR training images. In MMRDR, grade 0 accounts for 5,256 of 8,893 training images. The combined counts appear in Tab.~\ref{tab:counts}. The training sampler applies a threefold FGADR multiplier and grade multipliers of $(1,3,1,3,2)$ for grades 0--4. The configured number of samples per epoch is 6,000. The exact probability of each image also depends on the implementation of lesion oversampling and distributed sampling.
\subsection{Lesion annotations}
The four common FGADR channels (MA, HE, HEM and SE) have mask files for the 1,842 images. The records describe 159 IRMA files and 49 NV files across the collection. Files may contain empty masks. Missing masks are ignored by the implemented validity logic. This assumption must be checked against the dataset's annotation protocol before interpreting specificity for sparsely represented lesions. The common binary masks use values 0 and 255. The early data audit records thresholding at 127 for antialiased masks and using a single channel when RGB mask channels are identical.
\begin{table}[htbp]\centering\caption{Canonical lesion mapping for training and evaluation. The DDR strings HE and EX are remapped by semantic identity. A dash indicates a missing mapped annotation.}\label{tab:mapping}
\begin{tabular*}{\linewidth}{@{\extracolsep{\fill}}lllll@{}}\toprule Internal & Lesion & MMRDR index & DDR & TJDR index\\\midrule
0 & Microaneurysm & 0 & MA & 3\\
1 & Hard exudate & 1 & EX & 1\\
2 & Hemorrhage & 2 & HE & 2\\
3 & Soft exudate & -- & SE & 4\\
4 & IRMA & 3 (VB/IRMA) & -- & --\\
5 & Neovascularization & 4 & -- & --\\\bottomrule\end{tabular*}\end{table}
MMRDR supplies seven image-level lesion labels, including vitreous hemorrhage and retinal detachment. The latter two have no mapped FGADR channel and are excluded from the shared presence loss. Soft exudates lack an MMRDR target, giving the presence-validity vector $(1,1,1,0,1,1)$ in canonical channel order. All six mask-validity flags are zero for MMRDR. FGADR uses the mask-validity flags for presence supervision as well. MMRDR groups venous beading and IRMA into a single label, which maps to the IRMA channel in Tab.~\ref{tab:mapping}. This channel consequently has different annotation semantics across the sources.
\subsection{Benchmark inclusion rules}
APTOS2019 uses 3,657 local labeled images; five records were skipped due to a reported CSV issue. DDR grading excludes the ungradable class and includes 12,522 usable images. The DDR segmentation evaluation includes 757 paired images. TJDR uses 349 paired images in the local mask collection. BDRDR comprises 22,133 local images, including augmented derivatives. Its provenance and grouping by original image remain to be established. These are local image counts. Official challenge partitions and patient-level denominators require the original manifests.

\section{Evaluation metrics and derived error counts}\label{supp:metrics}
\subsection{Ordinal agreement and grading metrics}
Let $O$ denote the $5\times5$ confusion matrix with rows indexed by true grade. Let $E_{ij}=O_{i+}O_{+j}/N$ be the expected count under independent marginals and $W_{ij}=(i-j)^2/16$. Quadratic weighted kappa is
\begin{equation}
\kappa_w=1-\frac{\sum_{ij}W_{ij}O_{ij}}{\sum_{ij}W_{ij}E_{ij}}.
\end{equation}
Balanced accuracy averages the five grade recalls. Macro F1 averages the grade-specific harmonic means of precision and recall. Weighted F1 uses the grade supports as weights. Spearman correlation measures rank agreement between predicted and reference grades.
\begin{table}[htbp]\centering\caption{FGADR validation grade-level metrics for the selected checkpoint, as recorded in Journal 5.}\label{tab:pergrade}
\begin{tabular*}{\linewidth}{@{\extracolsep{\fill}}lrrrrr@{}}\toprule Grade & Support & Precision & Recall & F1 & Correct\\\midrule
0 & 15 & .833 & .333 & .476 & 5\\
1 & 32 & .543 & .781 & .641 & 25\\
2 & 89 & .854 & .787 & .819 & 70\\
3 & 97 & .815 & .773 & .794 & 75\\
4 & 43 & .600 & .698 & .645 & 30\\\bottomrule\end{tabular*}\end{table}
\subsection{Referral discrimination}
The binary target $r=\ind[y\geq2]$ defines the reported referable-DR task. AUROC evaluates ranking across decision thresholds; AUPRC is sensitive to positive-class prevalence. For hard grade predictions, the binary confusion matrix is computed by collapsing the grade confusion matrix at the grade-2 threshold.
\begin{table}[htbp]\centering\caption{Derived hard-grade referral confusion matrix on FGADR validation. This uses the five-class predictions.}\label{tab:binary}
\begin{tabular*}{\linewidth}{@{\extracolsep{\fill}}lrr@{}}\toprule & Predicted non-referable & Predicted referable\\\midrule
True non-referable & 37 & 10\\
True referable & 15 & 214\\\bottomrule\end{tabular*}\end{table}
Table~\ref{tab:binary} yields sensitivity $214/229=0.9345$, specificity $37/47=0.7872$, positive predictive value $214/224=0.9554$ and negative predictive value $37/52=0.7115$. The overall referral miss rate is $15/229=0.0655$. For grade 2 specifically, the missed referral fraction is $15/89=0.1685$. One of those images was assigned grade 0. For grade 4, 12 of 43 images were assigned grade 3, while one was assigned grade 2. These counts are distinct from score-threshold operating points reported in the main manuscript.

Table~\ref{tab:wilson} gives descriptive 95\% Wilson intervals for the observed proportions under an independent-image binomial assumption. They exclude uncertainty from checkpoint selection and clustering of images by patient.
\begin{table}[htbp]\centering\caption{Exploratory Wilson intervals derived from aggregate FGADR counts. The validation set was used for model selection.}\label{tab:wilson}
\begin{tabular*}{\linewidth}{@{\extracolsep{\fill}}lrrr@{}}\toprule Measure & Count & Estimate & 95\% interval\\\midrule
Grade 0 recall & 5/15 & 0.333 & [0.152, 0.583]\\
Grade 1 recall & 25/32 & 0.781 & [0.612, 0.890]\\
Grade 2 recall & 70/89 & 0.787 & [0.690, 0.859]\\
Grade 3 recall & 75/97 & 0.773 & [0.680, 0.845]\\
Grade 4 recall & 30/43 & 0.698 & [0.549, 0.814]\\
Hard-grade referral sensitivity & 214/229 & 0.934 & [0.895, 0.960]\\
Hard-grade referral specificity & 37/47 & 0.787 & [0.651, 0.880]\\
Grade-2 referral miss rate & 15/89 & 0.169 & [0.105, 0.260]\\
\bottomrule\end{tabular*}
\end{table}
\subsection{Calibration}
For probabilities $p$ and binary outcomes $r$, the Brier score is the average squared deviation $(p-r)^2$. Expected calibration error aggregates the discrepancy between empirical frequencies and mean predicted confidence within bins. The exact ECE target and binning convention should be confirmed in the evaluation module. The reported FGADR ECE is 0.0705 and Brier score 0.0869. Temperature scaling divides logits by a positive scalar $T$. The fitted temperature $T=0.686$ sharpens the logits under this convention. APTOS2019 ECE is reported as 0.0763 before and 0.0453 after temperature scaling with the FGADR-fitted temperature. Reliability curves require the original probabilities and labels.
\subsection{Segmentation}
Dice and IoU are computed from predicted and reference masks under the applicable annotation-validity flags. For a binary mask, $\mathrm{Dice}=2\mathrm{TP}/(2\mathrm{TP}+\mathrm{FP}+\mathrm{FN})$ and $\mathrm{IoU}=\mathrm{TP}/(\mathrm{TP}+\mathrm{FP}+\mathrm{FN})$. Precision is $\mathrm{TP}/(\mathrm{TP}+\mathrm{FP})$ and recall is $\mathrm{TP}/(\mathrm{TP}+\mathrm{FN})$. The reported pixel AUPRC is sampled; reproducible comparisons require the sampling and aggregation code, thresholds, and handling of empty reference masks. For sparse lesions, empty-mask handling and pixel sampling are particularly important to the reported metrics.

\section{Training procedure and development experiments}\label{supp:training}
\subsection{Initialization and phase configuration}
Training uses AdamW and bfloat16 mixed precision, with selected loss calculations in full precision. Visara starts from the previously trained FGADR dual-encoder checkpoint. During the first adaptation phase, all RETFound blocks are unfrozen and the learning rate is $5\times10^{-7}$. The subsequent phase uses a learning rate of $10^{-5}$ and EMA with decay 0.9999. The final model corresponds to phase 2, epoch 19 of the revised run. We use the EMA weights for every benchmark. Training was performed on NVIDIA A100 GPUs. Benchmark inference used an A100 80 GB GPU. The reported grading batch size was eight and the segmentation-heavy batch size was four, subject to the memory limits of individual runs.

The first model (V1) trained grading and segmentation heads on one retinal encoder. V2 introduced a separate SAM image encoder for spatial tasks. A subsequent auxiliary mask decoder reintroduced direct pixel-level supervision to RETFound. V3 initialized from the V2 referral-AUROC checkpoint and adapted the model jointly on FGADR and MMRDR. All 24 RETFound blocks were unfrozen during V3 adaptation.
\begin{figure}[htbp]
\centering\includegraphics[width=\linewidth]{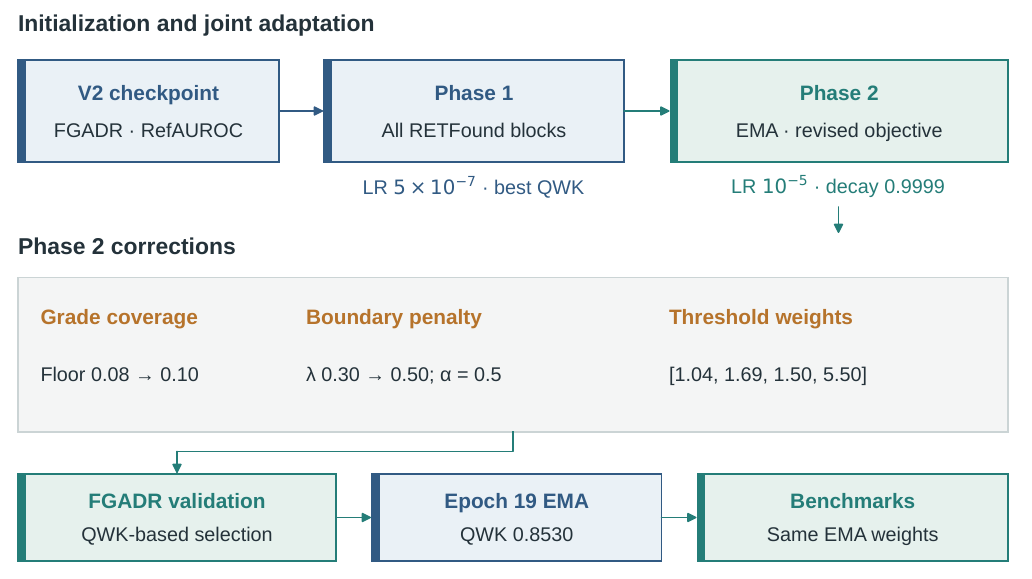}
\caption{Final training recipe recorded in the development journals. The joint model starts from the V2 FGADR referral-AUROC checkpoint. The revised second phase resumes from the best-QWK phase-1 checkpoint (epoch 81, QWK 0.8249), applies the documented coverage and boundary changes and increases the highest threshold weight to 5.50. The epoch-19 EMA checkpoint is selected on FGADR validation and held fixed for benchmarking. The corrections occurred during development and were not isolated ablations.}\label{fig:recipe}
\end{figure}
Figure~\ref{fig:recipe} summarizes the final training schedule and checkpoint selection.
\begin{table}[htbp]\centering\caption{Documented training settings for the final development iteration. The phase-specific loss schedule is reconstructed from the version-2 configuration and documented version-3 overrides. It requires confirmation against the final YAML.}\label{tab:train}
\begin{tabular*}{\linewidth}{@{\extracolsep{\fill}}lcc@{}}\toprule Setting & Phase 1 & Phase 2 (revised)\\\midrule
Initial learning rate & $5\times10^{-7}$ & $10^{-5}$\\
Configured epoch budget & 100 & 60\\
Ordinal BCE coefficient & 2.0 & 1.2\\
Categorical CE coefficient & 2.0 & 0.5\\
Primary segmentation & 2.0 & 2.0\\
MA refinement & 1.0 & 1.0\\
Presence & 0.4 & 0.4\\
Head consistency & 0.10 & 0.05\\
Grade coverage & 0.30 & 0.20\\
Grade-2 boundary penalty & 0.50 & 0.50\\
Auxiliary segmentation & 0.20 & 0.30\\
Coverage floor & 0.08 & 0.10\\
Ordinal positive weights & (1.04, 1.69, 4.69, 12.32) & (1.04, 1.69, 1.50, 5.50)\\
EMA decay & -- & 0.9999\\\bottomrule\end{tabular*}\end{table}
The phase-2 objective weights in Tab.~\ref{tab:train} reflect the final documented grade-2 penalty and positive weight modifications. The grade-4 positive weight was initially reduced to 4.00 before increasing to 5.50. The phase-1 run stopped after epoch 91, with its best-QWK checkpoint used to initialize phase 2. The selected phase-2 epoch is 19. The reported training loss at epoch 19 is 3.653; the individual components include ordinal loss 0.525, CE 0.950, segmentation 0.511, presence 2.015, auxiliary segmentation 0.682, coverage 0.028, boundary 0.063 and consistency 0.028. These are the logged components before confirming the exact normalization and weighting.
\subsection{Grade collapse and revised training}
In the initial phase-2 run, grade-2 recall fell from approximately 0.55 at epoch 5 to 0.34 at epoch 15. At epoch 15, 42 of 89 grade-2 images were assigned grade 3. The revised run changed the positive weights for the higher cumulative thresholds, increased the coverage floor from 0.08 to 0.10, and introduced a cost for overgrading grade 2. The coefficient of the boundary penalty increased from 0.30 to 0.50. A later adjustment increased the grade-4 threshold positive weight from 4.00 to 5.50. The selected epoch achieved QWK 0.8530 and referral AUROC 0.9260.
\begin{figure}[htbp]\centering\includegraphics[width=.96\linewidth]{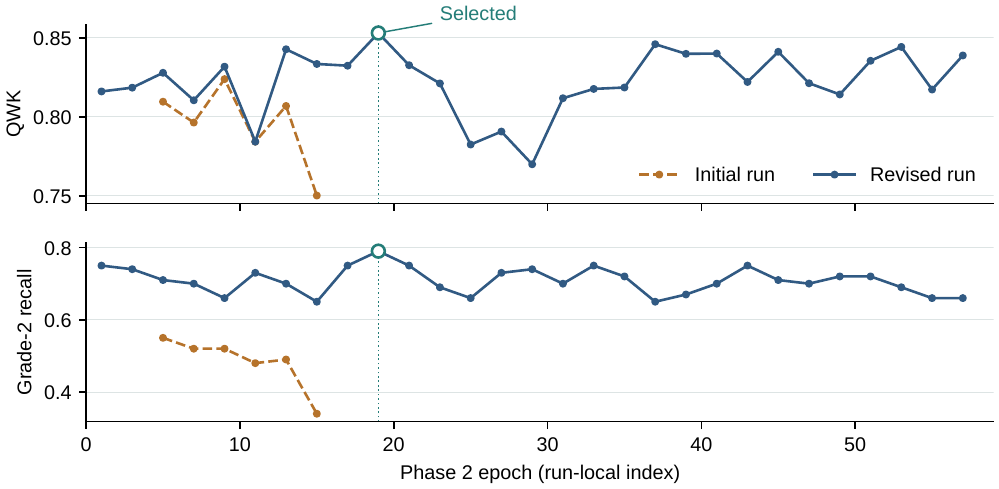}\caption{Recorded initial and revised phase-2 training trajectories. Epoch indices are local to each run. The revised schedule includes several simultaneous changes and a subsequent grade-4 weight adjustment. The dotted vertical line marks the selected checkpoint.}\label{fig:trajectory}\end{figure}
Grade-2 recall recovers in the revised run (Fig.~\ref{fig:trajectory}). The same run reaches its highest validation QWK at epoch 19, after which agreement fluctuates below the peak. The revision changed multiple loss settings together. Component-level effects require matched runs that vary one setting at a time.
\subsection{Historical model versions}
The single-encoder V1 model reached QWK 0.750 at phase 1 epoch 99. Its grade-1 recall was 0.75, but grade-3 recall was only 0.01. V2 reached QWK 0.7921 and a peak mild-grade recall of 0.25 at recorded development milestones that need not coincide. V3 added MMRDR and revised the optimization schedule. The selected joint-training checkpoint reaches grade-2 recall of 0.787.
\begin{table}[htbp]\centering\caption{Development milestones across successive training configurations. V2 peak QWK and referral AUROC occur at different epochs. Weights for its peak-QWK epoch were not preserved.}\label{tab:versions}
\begin{tabularx}{\linewidth}{@{}lrr>{\raggedright\arraybackslash}X@{}}\toprule Version/checkpoint & QWK & Ref. AUROC & Comment\\\midrule
V1 phase 1 ep99 & .750 & -- & Peak recorded V1 QWK \\
V1 phase 2 ep35 & .730 & .889 & Single RETFound encoder\\
V2 ep53 & .7921 & -- & Peak logged QWK, weights unavailable\\
V2 ep61 & .7779 & .9256 & Initialization used for V3\\
V2 ep65 & .7863 & .9245 & Available QWK checkpoint\\
V3 phase 1 ep81 & .8249 & -- & Initialization used for revised phase 2\\
V3 phase 2 ep19 & .8530 & .9260 & Selected final checkpoint\\\bottomrule\end{tabularx}\end{table}
Table~\ref{tab:versions} traces the recorded development checkpoints. Changes in supervision, sampling, losses and training schedules accompany the architectural revisions. These runs document model selection and motivate controlled comparisons.
\subsection{Additional checkpoint experiments}
A short third phase used learning rate $2\times10^{-6}$. The journal reports QWK 0.8088 and 0.8208 at epochs 21 and 23; the run was subsequently stopped. A two-checkpoint ensemble of phase-2 epochs 19 and 53 was evaluated with five mixing ratios from 50:50 to 70:30. The reported QWK was 0.8392 and referral AUROC 0.9130 for every ratio. All five mixtures have identical reported metrics. Verification requires the ensemble inference script and saved logits. We retain the single epoch-19 checkpoint.

\section{Extended benchmark results}\label{supp:bench}
\subsection{Grading and operating points}
\begin{table}[htbp]\centering\caption{Per-grade recall reported by the benchmark summaries.}\label{tab:recallall}
\begin{tabular*}{\linewidth}{@{\extracolsep{\fill}}lrrrrr@{}}\toprule Dataset & G0 & G1 & G2 & G3 & G4\\\midrule
FGADR val & .333 & .781 & .787 & .773 & .698\\
MMRDR test & .953 & .162 & .154 & .280 & .866\\
APTOS2019 & .895 & .068 & .206 & .358 & .597\\
DDR & .951 & .083 & .148 & .169 & .923\\
BDRDR & .880 & .092 & .027 & .158 & .640\\\bottomrule\end{tabular*}\end{table}
The held-out and external datasets have lower recall of grades 1 and 2 than FGADR validation (Tab.~\ref{tab:recallall}). The APTOS summary reports a categorical referral AUROC of 0.9169 compared with ordinal AUROC 0.9102. For FGADR validation the corresponding values are 0.9276 and 0.9260. The APTOS grade-2-to-grade-0 error is reported as 0.119, and grade-1-to-grade-0 as 0.514. These transition rates exclude other assignments below the referral boundary.
\begin{table}[htbp]\centering\caption{Reported operating points. Observed APTOS sensitivities were not available in the supplied summary.}\label{tab:suppop}
\begin{tabular*}{\linewidth}{@{\extracolsep{\fill}}llrrrr@{}}\toprule Dataset & Target sensitivity & Observed sensitivity & Specificity & PPV & NPV\\\midrule
FGADR val & .90 & .904 & .787 & .954 & .627\\
FGADR val & .95 & .952 & .660 & .932 & .738\\
APTOS2019 & .90 & -- & .741 & .704 & .916\\
APTOS2019 & .95 & -- & .628 & .636 & .949\\\bottomrule\end{tabular*}\end{table}
The operating points in Tab.~\ref{tab:suppop} use dataset-specific ROC thresholds. Testing threshold transfer requires retaining the thresholds fitted on a development partition and applying them unchanged to independent test images.
Figure~\ref{fig:transfer} displays the transfer metrics for the fixed checkpoint.
\subsection{Segmentation by channel}
\begin{table}[htbp]\centering\caption{Full reported external segmentation metrics. Missing sampled AUPRC values are unavailable.}\label{tab:segall}
\begin{tabular*}{\linewidth}{@{\extracolsep{\fill}}llrrrrr@{}}\toprule Dataset & Lesion & Dice & IoU & Precision & Recall & Pixel AUPRC\\\midrule
TJDR & MA & .1228 & .0654 & .0666 & .7873 & .0599\\
 & HE & .3087 & .1825 & .1895 & .8318 & .2264\\
 & HEM & .4130 & .2602 & .2742 & .8357 & .4014\\
 & SE & .1167 & .0620 & .0622 & .9468 & .1071\\\midrule
DDR & MA & .1314 & .0703 & .0767 & .4592 & .2384\\
 & HE & .3288 & .1967 & .2041 & .8443 & --\\
 & HEM & .4024 & .2518 & .2934 & .6401 & .4468\\
 & SE & .1032 & .0544 & .0549 & .8756 & --\\\bottomrule\end{tabular*}\end{table}
Table~\ref{tab:segall} gives the full pixel-level metrics by lesion channel. The high recall and comparatively low precision for TJDR soft exudates warrant examining false-positive regions, segmentation thresholds and reference mask sizes. FGADR Dice by channel is 0.078 (MA), 0.420 (HE), 0.372 (HEM), 0.100 (SE), 0.051 (IRMA) and 0.245 (NV). The reported mean is 0.211. For comparisons over the common four channels, the arithmetic mean of the FGADR values is 0.2425, which is close to the two reported external means. A direct comparison of these means requires matching aggregation, threshold and annotation conventions.

\section{Reproducibility and evaluation boundaries}\label{supp:repro}
\subsection{Inference configuration}
The selected checkpoint is the phase-2 best-QWK checkpoint corresponding to epoch 19. All benchmark runs use the EMA shadow weights. The supplied report names dedicated benchmark scripts for APTOS2019, MMRDR, TJDR, BDRDR and DDR. Single-GPU benchmark inference used NVIDIA A100 80 GB hardware and bfloat16 precision. The APTOS2019 run processed 3,657 images in a reported 911 seconds; the elapsed time includes the recorded benchmark workflow and should not be treated as a standardized latency measurement. The local run reduced batch size after a memory exhaustion event.
\subsection{Data and implementation provenance}
The reported training environment used PyTorch 2.5.1 with CUDA 12.1 binaries and FlashAttention 2.8.3 on A100 GPUs. The original benchmark outputs, split manifests, final configuration, versioned code and selected weights are required for a full rerun. The figures and tables use the recorded aggregate metrics and derived counts. The architecture figure uses a CC0 reference fundus photograph, credited in its caption. Its output glyphs are illustrative.
\subsection{Scope of the study}
Evaluation is retrospective at the image level. The grade-based referral target is grade 2 or higher. Diabetic macular edema, image quality, patient-level aggregation and repeat-image overlap require separate assessment. No prospective clinical study or clinician workflow evaluation has been reported.
\subsection{Additional evidence required for a controlled comparison}
A grading-only RETFound baseline would isolate the effect of adding lesion objectives. Separate ablations would remove auxiliary segmentation, grade coverage and the asymmetric grade-2 penalty. To isolate the effect of additional MMRDR supervision, compare FGADR-only and joint-source training at fixed initialization, update budget and model-selection protocol. Independent test partitions, multiple seeds and paired uncertainty estimates would support these comparisons. Lesion faithfulness can be tested through image-region interventions on grading predictions. Object-level segmentation evaluation requires a predefined lesion-matching protocol.

\section{Clinical reference: DR severity and lesion terminology}\label{supp:clinical}
Table~\ref{tab:clinicalgrades} summarizes the five severity categories. The grade-based referral label used in Visara begins at grade 2. Assessment of diabetic macular edema and ungradable images requires additional information.
\begin{table}[htbp]\centering
\caption{Clinical interpretation of the five severity labels, following the International Clinical DR Severity Scale as reproduced by Lin et al.~\cite{hu2020sustechsysu}, Table 1.}\label{tab:clinicalgrades}
\begin{tabularx}{\linewidth}{@{}l l X@{}}\toprule
Grade & Severity & Typical clinical findings \\\midrule
0 & No apparent DR & No visible DR abnormalities. \\
1 & Mild NPDR & Microaneurysms only. \\
2 & Moderate NPDR & Abnormalities beyond microaneurysms, below the severe NPDR criteria. \\
3 & Severe NPDR & Extensive intraretinal hemorrhages, venous beading or prominent IRMA, without proliferative signs. \\
4 & PDR & Neovascularization or vitreous/preretinal hemorrhage. \\\bottomrule
\end{tabularx}\end{table}
\subsection{Fundus reference photographs}
\begin{figure}[htbp]\centering
\includegraphics[width=\linewidth]{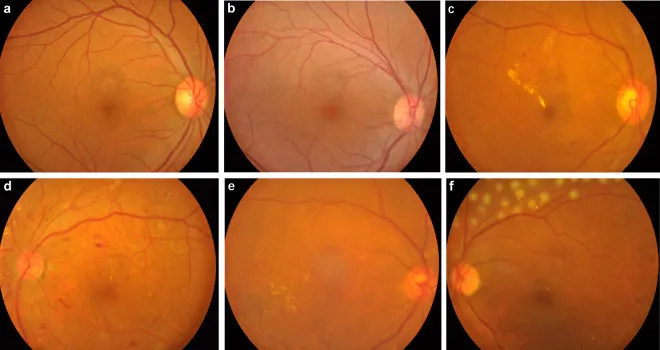}
\caption{Fundus photographs from Lin et al.~\cite{hu2020sustechsysu}, Fig.~3 (CC BY 4.0). Panels (a)--(e) show grades 0--4, respectively. Panel (f) shows a laser-treated retina, outside the five Visara output grades. Reproduced from the supplied source image without changing the photographs.}\label{fig:clinical_stages}
\end{figure}

\begin{figure}[htbp]\centering
\includegraphics[width=.76\linewidth]{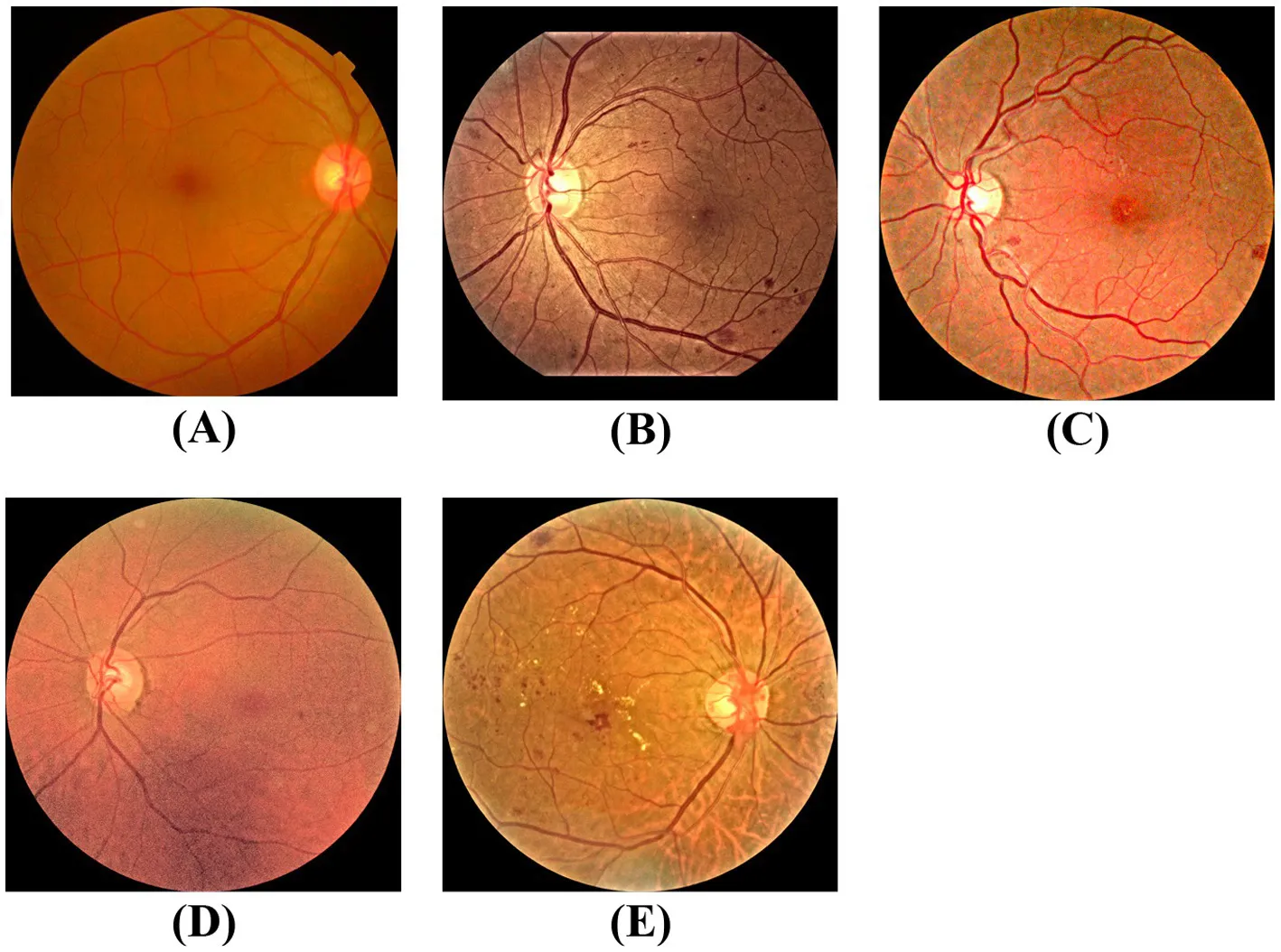}
\caption{Additional examples from Rahman Ema and Chandra Shill~\cite{ema2025dr}, Fig.~1 (CC BY). The source labels panels (A)--(E) as normal, NPDR, moderate NPDR, severe NPDR and PDR, respectively. The source labels are retained.}\label{fig:frontiers_grades}
\end{figure}

Figure~\ref{fig:clinical_stages} shows the five grades and an additional laser-treated case from the SUSTech--SYSU dataset. Figure~\ref{fig:frontiers_grades} provides a second published set of examples. The normal photograph in Fig.~\ref{fig:architecture} is an anatomical reference.
\subsection{Lesion appearances and annotations}
\begin{figure}[htbp]\centering\includegraphics[width=\linewidth]{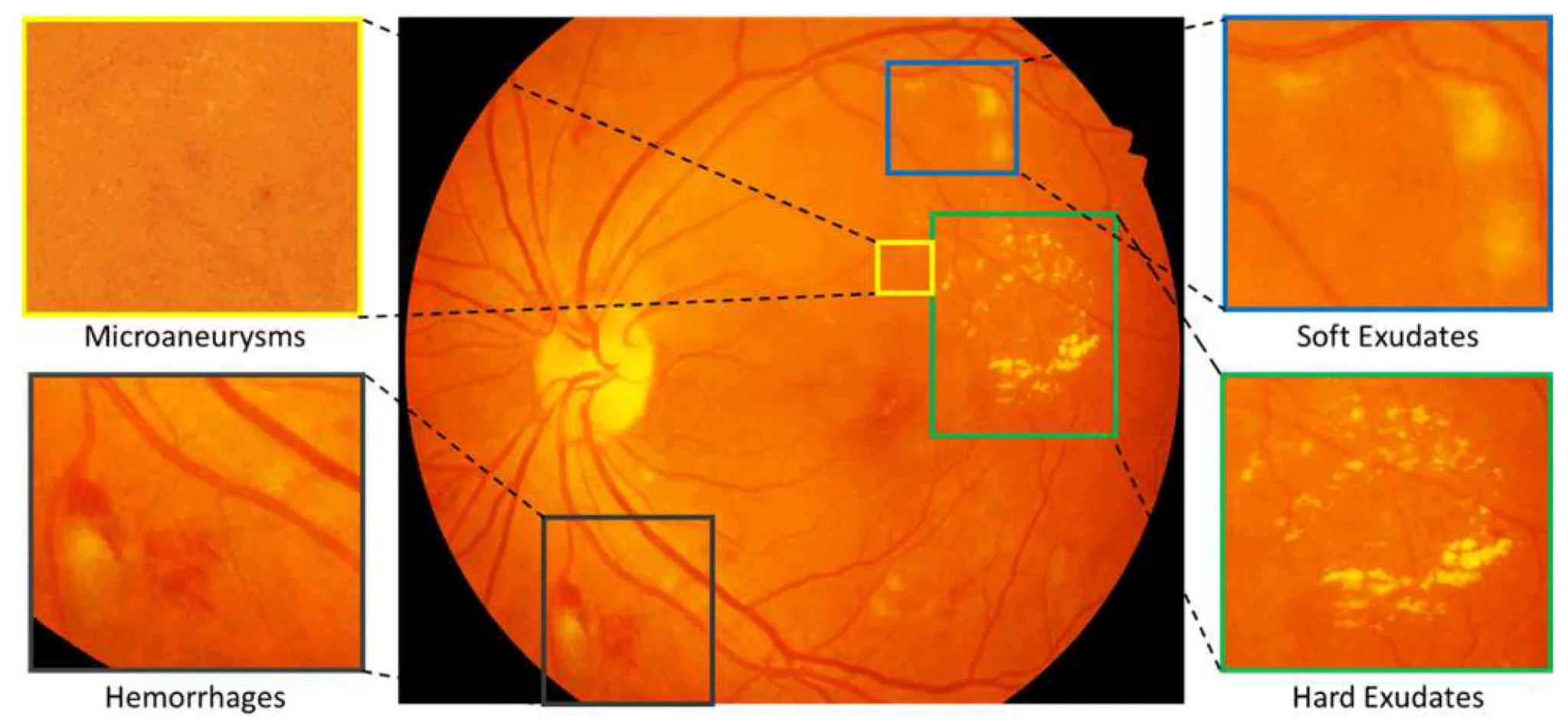}
\caption{Magnified lesion regions from Porwal et al.~\cite{porwal2018idrid}, Fig.~1 (CC BY 4.0). Reproduced from the supplied source image.}\label{fig:clinical_lesions}\end{figure}

\begin{figure}[htbp]\centering\includegraphics[width=\linewidth]{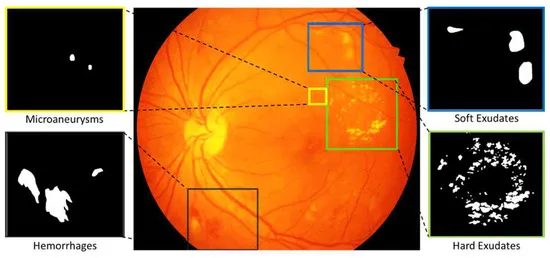}
\caption{Reference lesion annotations from Porwal et al.~\cite{porwal2018idrid}, Fig.~2 (CC BY 4.0). Reproduced from the supplied source image.}\label{fig:clinical_masks}\end{figure}

\begin{figure}[htbp]\centering\includegraphics[width=.76\linewidth]{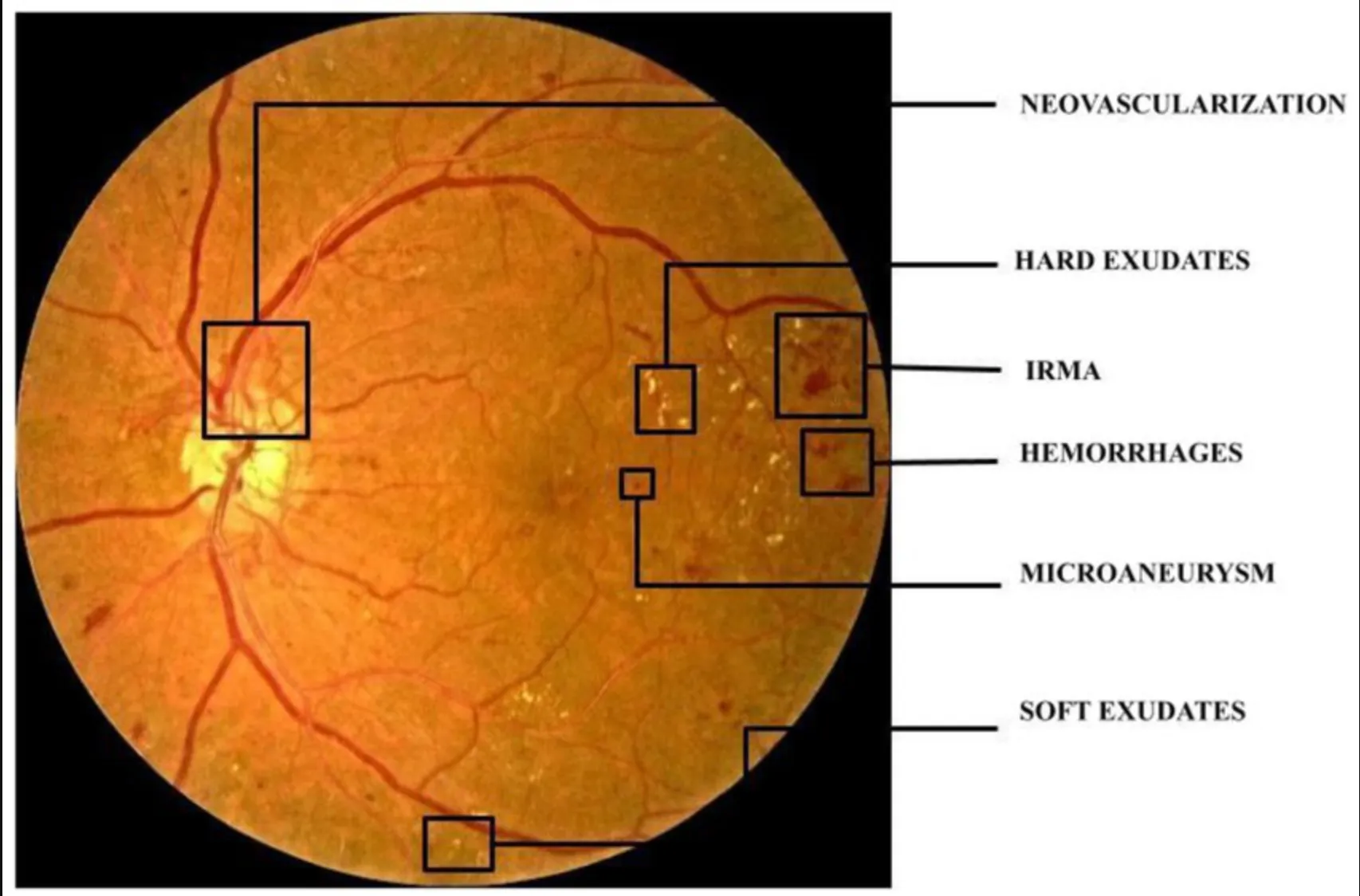}
\caption{Annotated fundus photograph from Rahman Ema and Chandra Shill~\cite{ema2025dr}, Fig.~2 (CC BY). The source annotations identify the six lesion categories.}\label{fig:frontiers_lesions}\end{figure}

\begin{figure}[htbp]\centering\includegraphics[width=.67\linewidth]{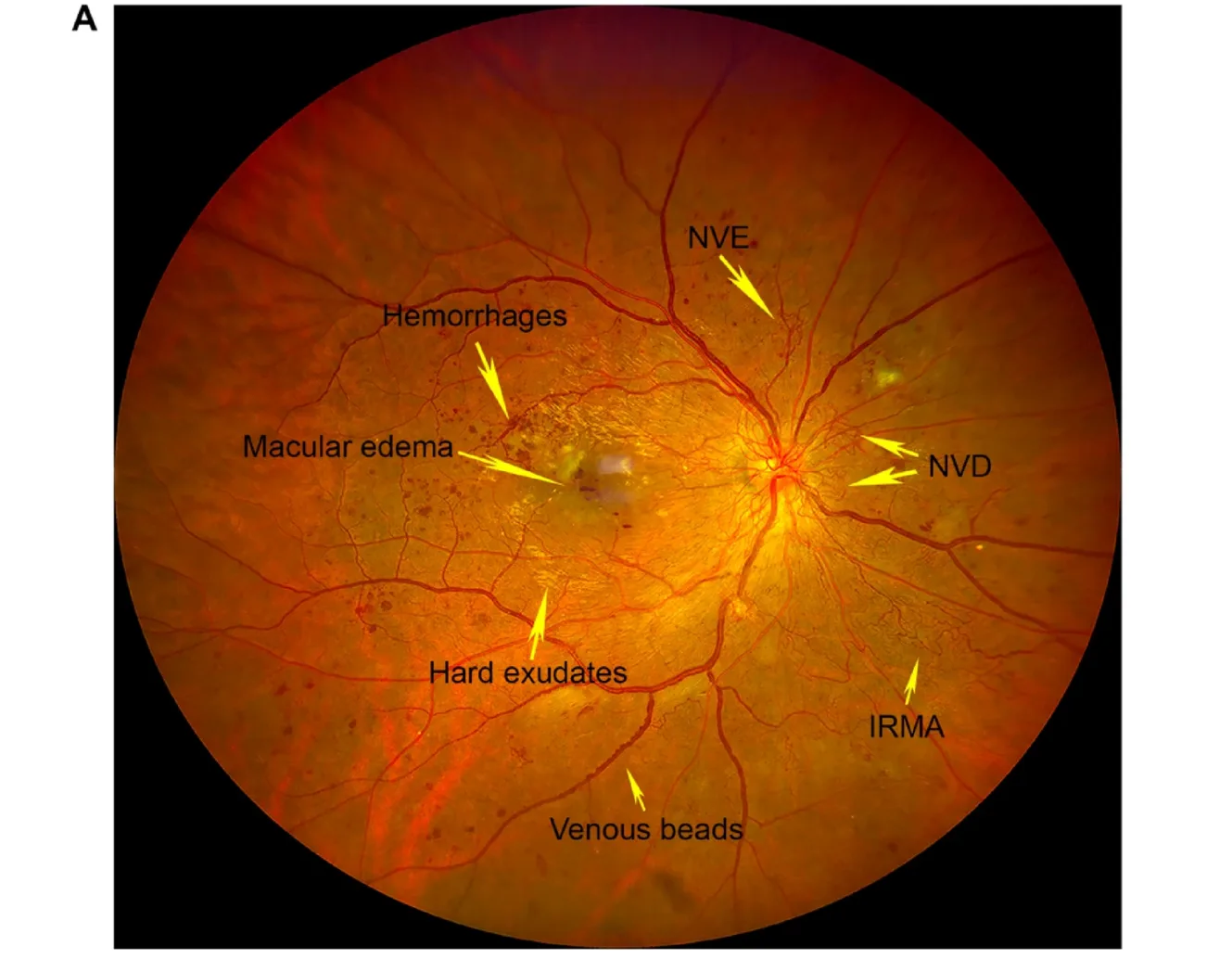}
\caption{Wide-field color fundus photograph from Sheng et al.~\cite{sheng2024irma}, Fig.~1A (CC BY 4.0). NVD and NVE denote neovascularization of the disc and elsewhere, respectively. Only the fundus panel is reproduced.}\label{fig:vascular_lesions}\end{figure}

Table~\ref{tab:clinical_lesions} describes the six output channels. Figures~\ref{fig:clinical_lesions} and~\ref{fig:clinical_masks} show magnified lesion regions and reference masks, respectively. Figure~\ref{fig:frontiers_lesions} labels the six lesion categories on a fundus photograph. Its boxes mark regions of interest. Figure~\ref{fig:vascular_lesions} illustrates vascular abnormalities, including IRMA and neovascularization.
\begin{table}[htbp]\centering
\caption{Typical appearances of the six lesion categories.}\label{tab:clinical_lesions}
\begin{tabularx}{\linewidth}{@{}l l X@{}}\toprule
Channel & Lesion & Typical appearance \\\midrule
MA & Microaneurysm & Small, discrete red dot. \\
HE & Hard exudate & Yellow-white lipid deposit with relatively sharp margins. \\
HEM & Hemorrhage & Retinal blood deposits, often dot, blot or flame shaped. \\
SE & Soft exudate & Pale cotton-wool spot with indistinct margins. \\
IRMA & Intraretinal microvascular abnormality & Abnormal intraretinal vascular channels. \\
NV & Neovascularization & Abnormal new vessels on the disc or elsewhere on the retina. \\\bottomrule
\end{tabularx}\end{table}
These published images illustrate the clinical labels. They are not presented as Visara predictions. Appendix~\ref{supp:data} specifies the training-label mappings.

\end{document}